\documentclass[runningheads,orivec]{llncs}
\usepackage[T1]{fontenc}
\usepackage{amsmath,amssymb,booktabs,graphicx}
\usepackage{tikz}
\usepackage{xurl}
\usepackage[hidelinks,pdfusetitle]{hyperref}
\definecolor{ink}{HTML}{19435E}
\definecolor{sea}{HTML}{00766F}
\begin{document}
\title{Estimating Chart Difficulty in Vertical Scrolling Rhythm Games: A Case Study of osu!mania}
\titlerunning{Chart Difficulty in Vertical Scrolling Rhythm Games}
\author{Wenhao CHU}
\authorrunning{W. Chu}
\institute{%
  Information Hub, The Hong Kong University of Science and Technology (Guangzhou), Guangzhou, China
  \\\email{wchu663@connect.hkust-gz.edu.cn}
}
\maketitle
\begin{abstract}
In vertical scrolling rhythm games (VSRGs), a difficult chart played mostly by experts may have a higher mean score than an easier chart. How can we rank new charts before they attract any scores? We study osu!mania by comparing the best accuracies attained by the same player on two charts in the same 180-day period. From these comparisons we train a convolutional network with self-attention to rate charts from their note sequences and timing tolerances. A chart-specific threshold selects the positions that contribute to each rating. For four-key charts we withhold both accounts and chart sets from training and calibration. On 788,061 retrospective comparisons from 4,266 accounts, a three-network ensemble achieves 77.29\% weighted pair accuracy, compared with 74.74\% for Sunny. On the 787,673 comparisons covered by Columnist, the ensemble achieves 77.29\% and Columnist 71.41\%. In a separate validation study we train the model from scratch for each of two layouts. With seven keys it achieves 80.13\%, compared with 70.50\% for the official star rating and 78.12\% for Sunny.
\end{abstract}
\section{Introduction}
In a vertical scrolling rhythm game (VSRG), notes travel along lanes towards a judgement line. A \emph{chart} specifies which keys to press, when to press them and how long to hold them. Players often publish several charts for one song, ordered by difficulty. A player looking for a different song of similar difficulty must compare charts by different authors.

What should a difficulty ranking predict? Franks et al.~\cite{franks2023stepmania} learn to reproduce the ratings assigned by StepMania chart authors and collect 217 player judgements on 105 pairs for which the models or ratings disagree. The VSRG Dan Estimation Benchmark~\cite{vsrgBenchmark} compares predictions with community grades for four-key charts. We ask a related question that can be studied from ordinary play: \emph{On which of two charts does the same player achieve the higher accuracy?}

We study osu!mania~\cite{osuModes}, a VSRG in which the number of keys varies between charts. Simply averaging scores on each chart can be misleading because players choose what to play. Among 1,868 frequently played chart pairs in our four-key training data, the order of the two means reverses in 341 cases when we restrict both averages to the same players and periods (Sect.~\ref{sec:data}). We therefore compare a player's best performances within a period of 180 days and use these comparisons to learn a common ranking.

With enough scores, one can estimate chart difficulties jointly with player abilities, as in BiRating for Beat Saber~\cite{casanova2025birating}. We seek a rating that, like the official star rating~\cite{osuSR}, can be computed even for a chart with no scores. We use scores on other charts to train a network that takes only the note sequence and timing tolerance as input. Since a brief passage can account for much of a chart's difficulty, we let the network score individual positions and adapt the fraction of notes contributing to the rating to each chart.

Our main study evaluates this ranking on held-out accounts and four-key chart sets. We also test how the pooling rule affects the ranking and whether independently trained networks identify the same difficult passages. Section~\ref{sec:keys} examines a second layout, training separate models for four and seven keys.

\section{Inferring relative difficulty from play histories}
\label{sec:data}

\subsection{Measuring performance}
In osu!mania, accuracy measures how precisely a player times presses and releases. Under Classic scoring, Perfect, Great, Good, Ok, Meh and Miss are worth 300, 300, 200, 100, 50 and 0 points, respectively. For $N$ judgements worth $J$ points in total, we smooth the accuracy $J/(300N)$ by adding one judgement worth 250 points:
\begin{equation}
 A=\frac{J+250}{300(N+1)}.
\end{equation}
This keeps $\log(1-A)$ finite even for a perfect play.

We combined six public osu! data releases~\cite{ppyData} from 2026: random samples of 10,000 accounts on 13 July, 1 August, 1 September and 5 November, and the top 1,000 and top 10,000 accounts on 1 September. After deduplication we retained normal-speed four-key plays under Classic scoring, allowing only Mirror, Sudden Death and Perfect as additional modifications. We required at least 20 eligible plays per account.

We divide each history into 180-day periods starting at the first eligible play. For each chart $i$ played at least twice in period $s$, we take the highest accuracy $A_{si}$. We retain this \emph{record} if $0.90<A_{si}\leq 0.995$, restricting attention to proficient performances below the accuracy ceiling.

\subsection{Partitioning the data}
We partition accounts and charts separately, keeping arrangements published together as a \emph{chart set} in the same partition. Our four-key test set comes from an earlier experiment on chart representations. It combines about 40\% of the accounts in each of five activity strata with a fixed list of charts. We withhold these accounts and all sets containing these charts from training and calibration.

We stratify the remaining accounts by record count and sets by number of players, using five strata for each. Within strata we assign 75\% of accounts and 80\% of sets to training and the rest to validation. We discard records for which the two assignments differ. The partitions thus share neither accounts nor sets, but overlap in calendar time.

\begin{table}[t]
\caption{Play histories after excluding charts with frequent changes in scroll velocity. The first numerical column includes records that cannot be paired. The two training rows refer to the exclusion of player periods described in Sect.~\ref{sec:training}.}
\label{tab:coverage}
\centering
\begin{tabular}{lrrrr}
\toprule
& All & \multicolumn{3}{c}{Periods with comparisons}\\
\cmidrule(lr){3-5}
Partition & Records & Periods & Records & Pairs\\
\midrule
Training, before filter & 256,459 & 17,524 & 249,978 & 4,920,549\\
Training, after filter  & 235,392 & 16,817 & 228,911 & 4,272,793\\
Validation & 22,084 & 3,213 & 20,228 & 117,450\\
Test & 99,117 & 10,805 & 94,126 & 788,061\\
\bottomrule
\end{tabular}
\end{table}

Two charts requiring identical actions can differ in how fast the notes move on screen. Since we model only the actions, we restrict all partitions to charts with relatively few changes in scroll velocity. We sample the scroll multiplier $v$ at 100~Hz and encode it as $\operatorname{clip}((\log_2 v)/2,-1.5,1.5)$. We count an onset at frame $t$ as affected by a change if the absolute first difference of this signal exceeds 0.1 in any frame from $t-99$ to $t$. Simultaneous onsets count separately and a hold counts once, at its onset. We exclude a chart if at least 35\% of its onsets are affected, removing 65 of the 1,357 test charts.

\subsection{Comparing two charts}
In personalised ranking, observing a player choose one item but not another may suggest a preference~\cite{rendle2009bpr}. For difficulty, the implication is ambiguous: a player may skip a chart because it is too easy or too hard. We require records on both charts from the same player in the same period.

To illustrate the effect of matching, we averaged each chart's records over all training periods before the filter in Sect.~\ref{sec:training}. For each chart pair we then restricted both means to periods containing both charts. Among 1,868 pairs with at least 100 common periods, the order reversed for 341 (18.3\%). Each chart pair counts once. Both player selection and sampling variation can contribute to these reversals.

For learning and evaluation we use individual comparisons with no minimum frequency per chart pair. Let $y_{sij}$ be 1 if $A_{si}>A_{sj}$, 0 if $A_{si}<A_{sj}$ and $1/2$ for a tie. A period with $n_s\geq 2$ records contributes $\binom{n_s}{2}$ pairs. To make its total weight proportional to the number of records rather than the number of pairs, we set
\begin{equation}
 w_{sij}=\frac{2}{n_s-1}, \qquad \sum_{i<j} w_{sij}=n_s.
 \label{eq:weight}
\end{equation}
Equivalently, we draw one record uniformly from all comparable records and a second uniformly from the other records in that period. Popular charts receive more weight, but an additional attempt at the same chart does not.

Of the 1,292 test charts in 1,079 sets, 1,289 charts in 1,076 sets occur in at least one comparison. Altogether, 4,266 accounts contribute the 788,061 test comparisons in Table~\ref{tab:coverage}, covering 194,841 distinct pairs of charts.

\section{Learning a difficulty rating}
\label{sec:model}
A player's identity determines which records we compare, but does not enter the rating function. We fit the same function to both charts in a pair and use the difference between their ratings to predict which chart yielded the higher accuracy.

\subsection{A model for paired comparisons}
Let $i\succ j$ denote the event that a player attains a higher accuracy on chart $i$ than on chart $j$. In the Bradley--Terry model~\cite{bradley1952}, the log odds of $i\succ j$ are proportional to the difference in difficulty $d_j-d_i$, so that the higher accuracy is expected on the easier chart.

The same difference in difficulty need not imply the same degree of agreement among players. When one chart requires several keys to be struck simultaneously and the other consists of single notes, for instance, the outcome may depend on a player's facility with chords. We allow the degree of agreement to vary by learning a log scale $u_i$ for each chart:
\begin{equation}
 x_{ij}=\frac{d_j-d_i}{\sqrt{(\exp(2u_i)+\exp(2u_j))/2}},
 \qquad P_{\mathrm{train}}(i\succ j)=\sigma(\beta_{\mathrm{tr}}x_{ij}).
 \label{eq:bt}
\end{equation}
Here $\sigma$ is the logistic function and $\beta_{\mathrm{tr}}>0$ a common slope. Setting all $u_i=0$ recovers Bradley--Terry. Increasing either scale moves the probability towards $1/2$ without changing the ranking. A similar normalisation occurs in the Thurstone model of image quality used by Zhang et al.~\cite{zhang2021uncertainty}. We estimate $d$ and $u$ jointly by minimising binary cross-entropy against $y_{sij}$. In the absence of separate supervision for $u$, the scales may absorb errors in the ratings as well as disagreement among players.

\subsection{Representing a chart}
For each key we sample three time series at 100~Hz indicating presses, sustained holds and releases. We smooth press and release impulses with a Gaussian kernel of standard deviation 8~ms. We account for the chart's timing tolerance, called Overall Difficulty (OD), only in the final rating, so the encoder sees just the note sequence.

Three temporal convolutions of width five with GELU activations and 64, 64 and 96 output channels encode the immediate succession of notes. A stride of two in the third gives one vector every 20~ms. We then apply two stacks of six residual blocks separated by one layer of bidirectional self-attention. Each residual branch comprises layer normalisation, a width-three convolution, a GELU and a pointwise linear map. Dilations double from 1 to 32 within each stack.

Each of the four attention heads has dimension 24, uses rotary position embeddings and attends to at most 1,371 positions on either side. Both the attention and the feed-forward sublayer of hidden width 192 have residual connections. The second stack combines their outputs over a further 63 positions (1.26~s) on either side. Each output $h_t$ thus has a theoretical receptive field of about 60~s in the interior of a chart, hence the name H60.

\subsection{From individual passages to a chart rating}
Earlier studies have modelled the probability of missing an individual note~\cite{yang2010} or measured local performance from videos of play~\cite{manabe2024}. Our data give the number of misses but do not tell us whether they occurred in one short passage or throughout the chart.

We apply the same linear function to each $h_t$ to obtain a score $r_t$. Taking the maximum of these scores would make a single difficult chord indistinguishable from a succession of equally difficult chords, whereas taking their mean could obscure a brief but demanding passage. We instead find the threshold $q$ at which the positive parts of the deviations $r_t-q$ have a prescribed root mean square over all notes.

We give each note unit weight, assigning the full weight to the onset of a tap and half each to the onset and release of a hold. Let $p_t$ be the sum of these weights at position $t$ and $P=\sum_t p_t$. We do not smooth the weights. The threshold and the difficulty of the chart are given by
\begin{equation}
 \frac{1}{P}\sum_t p_t[r_t-q]_+^2 = 0.4^2,
 \qquad d=q+\gamma\,\widetilde{\mathrm{OD}},
 \label{eq:pool}
\end{equation}
where $[z]_+=\max(0,z)$, $\widetilde{\mathrm{OD}}$ denotes OD standardised over the training charts and $\gamma$ is a learned coefficient. The left-hand side decreases strictly until it reaches zero, so we can find the unique solution by bisection. We chose the constant 0.4 in an earlier validation experiment with fixed position scores.

If all scores above $q$ equal $R$ and account for a fraction $f$ of the note weight, then $q=R-0.4/\sqrt{f}$. For a given peak score, the rating thus increases with the fraction of the chart occupied by the passage. Adding easier notes below $q$ increases $P$ and lowers the rating, whereas inserting a rest has no effect if the position scores are unchanged.

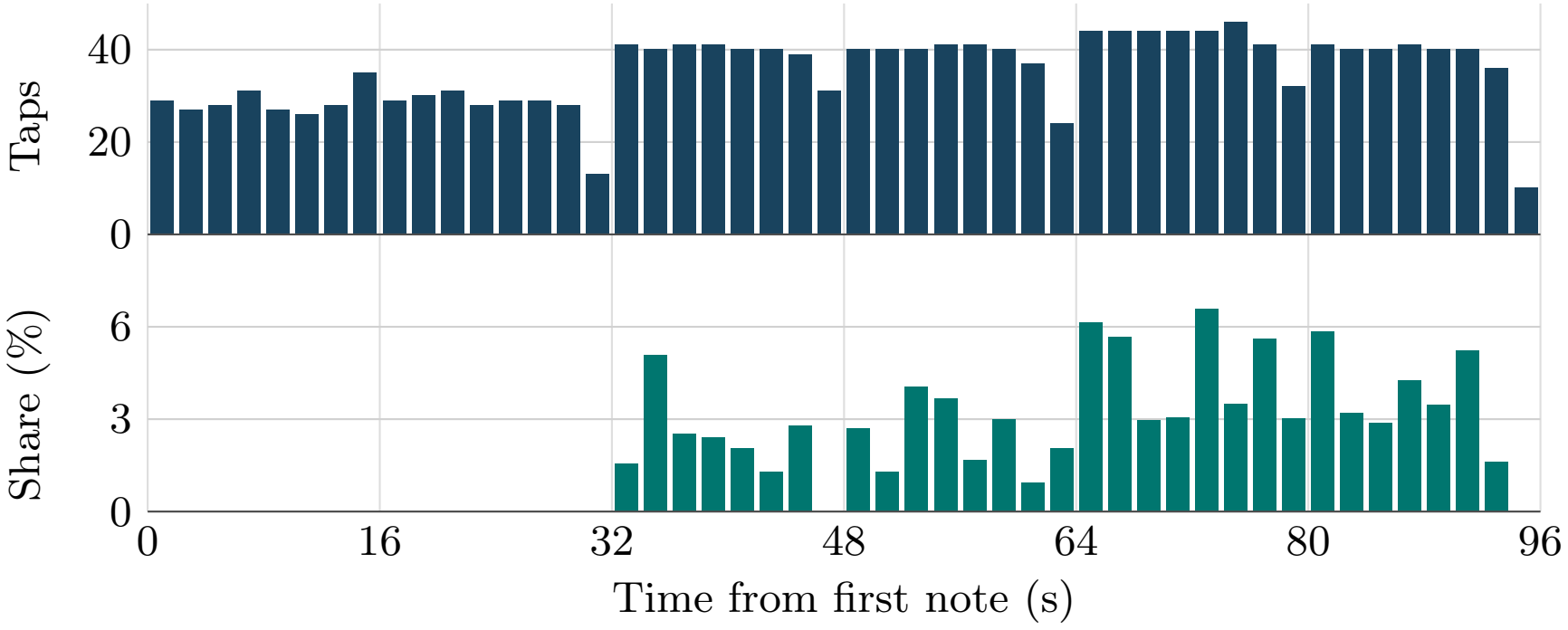
\begin{figure}[t]
\centering
\begin{tikzpicture}[x=.212cm,y=.225cm,font=\footnotesize]
\foreach \x in {0,8,...,48}{
  \draw[black!13] (\x,0) -- (\x,16.5);
  \node[below] at (\x,0) {\pgfmathparse{int(2*\x)}\pgfmathresult};
}
\foreach \y/\tick in {0/0,3/3,6/6,9/0,12/20,15/40}{
  \draw[black!18] (0,\y) -- (48,\y);
  \node[left] at (0,\y) {\tick};
}
\foreach \k/\taps/\share in {0/29/0.000,1/27/0.000,2/28/0.000,3/31/0.000,4/27/0.000,5/26/0.000,6/28/0.000,7/35/0.000,8/29/0.000,9/30/0.000,10/31/0.000,11/28/0.000,12/29/0.000,13/29/0.000,14/28/0.000,15/13/0.000,16/41/1.551,17/40/5.093,18/41/2.524,19/41/2.413,20/40/2.042,21/40/1.280,22/39/2.790,23/31/0.000,24/40/2.690,25/40/1.280,26/40/4.062,27/41/3.673,28/41/1.683,29/40/2.979,30/37/0.937,31/24/2.057,32/44/6.137,33/44/5.659,34/44/2.976,35/44/3.041,36/44/6.569,37/46/3.481,38/41/5.617,39/32/3.032,40/41/5.840,41/40/3.185,42/40/2.864,43/41/4.254,44/40/3.461,45/40/5.233,46/36/1.598,47/10/0.000}{
  \fill[ink] (\k+.1,9) rectangle (\k+.9,{9+.15*\taps});
  \fill[sea] (\k+.1,0) rectangle (\k+.9,\share);
}
\foreach \y in {0,9}{\draw[black!70] (0,\y)--(48,\y);}
\node[rotate=90] at (-4.1,12.5) {Taps};
\node[rotate=90] at (-4.1,3.5) {Share (\%)};
\node at (24,-2.9) {Time from first note (s)};
\end{tikzpicture}
\caption{A tap-only chart from the validation set. Each bar represents two seconds of play. The upper panel gives the number of taps and the lower panel their combined share of the derivative in Eq.~\eqref{eq:gradient}. We show the first network and the median chart by note count among the 17 tap-only charts in a random sample of 256.}
\label{fig:chart}
\end{figure}

As in sound event detection from recordings labelled only at the clip level~\cite{wang2019pooling}, the choice of pooling function also determines how the training signal is distributed over time. Implicit differentiation of Eq.~\eqref{eq:pool} gives
\begin{equation}
 \frac{\partial q}{\partial r_t}
 =\frac{p_t[r_t-q]_+}{\sum_k p_k[r_k-q]_+}.
 \label{eq:gradient}
\end{equation}
Since these derivatives sum to one, they specify how the loss gradient $\partial L/\partial q$ is divided among the $r_t$. In Fig.~\ref{fig:chart}, the first 32 seconds contain 448 of the 1,691 taps, yet none of their scores exceeds the threshold. The intervals beginning at 64 and 68 seconds contain 44 taps each, but the first receives more than twice the share of the second. Notes below $q$ can still influence neighbouring scores through the encoder.

A chart rating alone does not determine the position scores. For instance, the constant assignment $r_t=q+0.4$ at every note also satisfies Eq.~\eqref{eq:pool}. In Sect.~\ref{sec:ablations} we investigate to what extent networks trained independently arrive at similar assessments of the same passages.

For the log scale we use the features of all notes, including those below $q$. We average them with the same weights $p_t$ and set
\begin{equation}
 u=0.7\tanh\left(b+v^\top\operatorname{LayerNorm}
 \left(P^{-1}\sum_t p_t h_t\right)\right).
\end{equation}
This restricts the multiplicative scale $\exp(u)$ to $[\exp(-0.7),\exp(0.7)]$.

\subsection{Selection of training comparisons}
\label{sec:training}
We sample small groups of charts from a player period, so that a single evaluation of a chart can serve several comparisons. We use training data alone to fit the models that select periods and guide sampling.

\paragraph{Selection of periods.}
To reduce variation across random initialisations we tried excluding periods in which players scored better on apparently much harder charts. We averaged the raw ratings of three reference networks trained on approximately 500,000 comparisons each before excluding any periods. They use H60, predict difficulty alone and assign the entire weight of a hold to its onset.

Let $g_{ij}$ be the absolute difference between the reference ratings and $\mathcal I_s$ the set of pairs in period $s$ for which the player attained strictly higher accuracy on the chart rated harder. With $m_{si}$ denoting the number of plays of chart $i$ before taking the maximum, we compute
\begin{equation}
 S_5(s)=\frac{\sum_{(i,j)\in\mathcal I_s}5^{g_{ij}}}{\sum_i m_{si}} .
\end{equation}
We exclude the 707 training periods with $S_5>120$, retaining the players' other periods. We chose this cutoff in earlier work with a different accuracy range. Since a reversal may reflect genuine specialisation or an error in the reference ratings, we evaluate this filter separately in Sect.~\ref{sec:trainingresults}.

\paragraph{Sampling groups of charts.}
Our base procedure selects a period with probability proportional to $n_s$ and draws $\min(n_s,6)$ charts uniformly without replacement. We average the losses of all pairs in the group. Conditional on the period, each pair has the same inclusion probability. The expected loss of a group therefore equals the normalised loss under the weights in Eq.~\eqref{eq:weight}.

To sample groups with large estimated gradients more frequently, we divide the training accounts into five folds. For each fold from which we draw groups, we use three other folds to estimate a regularised table of chart difficulties and scales. On the remaining fold we fit the slope of the comparison model and draw pilot groups. For each group size we divide the pilot groups into quintiles according to the mean absolute logit of their pairs. Within each quintile $b$, we estimate
\begin{equation}
 M_b=\tfrac12\,\mathbb{E}_{S\in b}\left[
 \|\nabla_d L_S\|^2/C_d+\|\nabla_u L_S\|^2/C_u\right],
\end{equation}
where $L_S$ denotes the mean loss of group $S$ under the tabulated estimates. For a chart occurring in several pairs we sum its gradient contributions before squaring. The normalising constants $C_d$ and $C_u$ are the corresponding mean per-pair Fisher information traces in the pilot fold.

For each fold and group size we multiply the base probability of quintile $b$ by $\sqrt{M_b}$ and renormalise. We implement this distribution by rejection sampling, reverting to the base draw if a chart is absent from the table, fewer than 500 pilot groups have complete coverage or any quintile contains fewer than 50 groups. The loss is not corrected for the change in sampling probabilities. Thus the guided procedure deliberately gives a different relative weight to training comparisons, while evaluation always uses Eq.~\eqref{eq:weight}.

\subsection{Optimisation}
We initially train only the convolutions and the difficulty readout, with $u=0$ and $\beta_{\mathrm{tr}}=1$. For the first 100,000 comparisons we restrict the reference gap to $2\leq g_{ij}<4$. We draw these pairs from a separate stream of guided groups, refilling each step to its original size. We retain the relative pair weights and normalise them within the step. We then lift the restriction, insert the attention layer with zero-initialised output projections and train for another 200,000 comparisons.

We then add the zero-initialised scale head for two further stages of 200,000 and 400,000 comparisons. During these stages we also learn $\log\beta_{\mathrm{tr}}$ starting at zero, constraining $\beta_{\mathrm{tr}}$ to $[0.05,5]$. Each network thus sees approximately 900,000 comparisons, counting repeated draws. We restart AdamW at each stage and use a peak learning rate of $3\times10^{-4}$, except for the convolutions after the first stage, for which we use $10^{-4}$. During training we reverse the order of the four keys with probability one half and shift the chart by 0--19~ms, recomputing $p_t$ after the shift. At evaluation we use the original orientation and timing.

\section{Experimental setup}
\label{sec:eval}

\subsection{Evaluation criteria}
\emph{Pair accuracy} is the proportion of comparisons for which $(1+\operatorname{sign}(d_j-d_i))/2=y_{sij}$, weighted by Eq.~\eqref{eq:weight}. Only a predicted tie matches an observed tie (three in the four-key test set). For each period with at least ten charts we compute Spearman's correlation between $d_i$ and $\log(1-A_{si})$. We average defined correlations by list length to obtain $\rho_{\mathrm{lw}}$.

We train three four-key H60 networks (seeds 0, 1 and 2; 578,373 parameters each). Unless stated otherwise, we average their ratings $d_i$ and log scales $u_i$ separately. Each network need only score each chart once.

To assess the probabilities assigned to the two possible orders we use the record-weighted negative log-likelihood (NLL) in nats. After training, we replace the training slope in Eq.~\eqref{eq:bt} by a slope $\beta>0$ and allow a symmetric error rate $0\leq\epsilon<1/2$:
\begin{equation}
 \widehat P_{ij}=\epsilon+(1-2\epsilon)\sigma(\beta x_{ij}).
 \label{eq:calibration}
\end{equation}
We fit these parameters on validation comparisons separately for each network and for the ensemble. This leaves the ranking unchanged. For validation results we partition chart sets into five folds and, for each pair, exclude from calibration all comparisons involving either chart's fold. For test results we fit on the entire validation set ($\beta=1.10323$, $\epsilon=0.05453$ for the ensemble).

We separately evaluate pairs with one accuracy at least 96.5\% and the other below 96.5\%, retaining the original weights. We calibrate on the corresponding validation subset ($\beta=1.56450$, $\epsilon=0.03893$).

\subsection{Alternative difficulty ratings}
The official star rating~\cite{osuSR}, Sunny~\cite{sunny} and MinaCalc's overall MSD~\cite{minacalc} are rule-based ratings. They do not assign probabilities to the outcomes of our comparisons, so we evaluate them on pair accuracy and $\rho_{\mathrm{lw}}$.

Columnist~\cite{columnist2026} learns four-key rankings from tournament rounds, within-set star differences and changes in playback rate. Unlike H60, it uses scroll velocity. We apply the released difficulty head without refitting, keeping the original pair weights on common coverage.

We also evaluate a predictor trained on player scores using frozen CM3P embeddings~\cite{cm3p}. We combine its score linearly with OD, $\log(1+\text{note count})$ and log hit length, with and without Sunny and MSD. We standardise the features on validation charts and minimise the weighted logistic loss of score differences plus $10^{-3}$ times the squared coefficient norm. The CM3P predictor used different training records and allowed accounts to overlap between training and validation. We therefore fit the combinations on the 1,285 eligible charts from its original validation set, avoiding charts used to train the predictor.

\subsection{Sampling variability}
For paired 95\% intervals we resample accounts with replacement 2,000 times, carrying along all their periods and weights. We report the 2.5th and 97.5th percentiles of the differences, holding the models, calibration and charts fixed.

To assess sensitivity to the chart catalogue, we draw 500 subsets of 863 of the 1,079 test sets without replacement, recomputing Eq.~\eqref{eq:weight} after each restriction.

\section{Four-key results}
\subsection{Agreement with player performance}
\label{sec:ranking}
\begin{table}[t]
\centering
\caption{Agreement with players' scores. The second block restricts all three methods to the same pairs of charts rated by Columnist. The additional ratings for CM3P are Sunny and MSD.}
\label{tab:ranking}
\begin{tabular}{@{}lrr@{}}
\toprule
Scoring system & Pair accuracy (\%) & $\rho_{\mathrm{lw}}$\\
\midrule
\multicolumn{3}{@{}l}{\emph{Full test set (788,061 comparisons)}}\\
Official star rating & 65.147 & 0.4136\\
MinaCalc (MSD) & 69.598 & 0.5301\\
Sunny & 74.741 & 0.6432\\
CM3P + metadata & 65.227 & 0.4200\\
CM3P + metadata + ratings & 74.564 & 0.6419\\
H60, mean of three runs & 77.068 & 0.6933\\
H60, ensemble & \textbf{77.292} & \textbf{0.6974}\\
\midrule
\multicolumn{3}{@{}l}{\emph{Charts rated by Columnist (787,673 comparisons)}}\\
Columnist & 71.411 & 0.5694\\
Sunny & 74.738 & 0.6432\\
H60, ensemble & \textbf{77.292} & \textbf{0.6974}\\
\bottomrule
\end{tabular}
\end{table}

Sunny is the strongest rule-based rating (Table~\ref{tab:ranking}). Adding Sunny and MSD to the CM3P predictor raises accuracy from 65.23\% to 74.56\%, just short of Sunny alone.

The three H60 networks individually attain 77.05\%, 77.14\% and 77.02\% pair accuracy. Averaging their predictions increases accuracy by 0.22 percentage points over the mean of the three runs. The ensemble improves on Sunny by 2.55 points (95\% bootstrap interval $[2.37,2.74]$). It also yields the highest correlation on longer lists of charts.

H60 and Sunny usually give the same ordering. Comparisons for which the two ratings give opposite orders and the player's scores differ account for 14.10\% of the test weight. H60 is correct on 59.05\% of these comparisons.

\paragraph{Comparison with Columnist.}
Five short charts fall below Columnist's minimum input length. On the remaining 1,287 charts, H60 exceeds Columnist by 5.88 percentage points $[5.65,6.12]$ (Table~\ref{tab:ranking}). Opposite rankings with unequal player scores account for 19.81\% of the weight on this subset. H60 agrees with the player on 64.84\% of that weight.

Of these charts, 564 appear in Columnist's public label table. We therefore excluded every chart set represented among its four-key entries. This leaves 378 charts and 14,461 comparisons (1.89\% of the original weight). H60, Sunny and Columnist attain 77.18\%, 73.73\% and 72.88\%, respectively. The gap between H60 and Columnist is 4.30 points $[2.99,5.48]$ on this smaller sample. The public labels do not identify the charts used for pretraining, so we cannot rule out further overlap.

\subsection{Influence of the test charts}
\label{sec:catalogue}
\begin{table}[t]
\centering
\caption{Comparisons for which neither chart shares the specified attribute with a training or validation chart. Mass denotes the proportion of test weight retained. Gains over Sunny are in percentage points with 95\% account bootstrap intervals.}
\label{tab:unseen}
\begin{tabular}{lrrrl}
\toprule
Unseen attribute & Charts & Pairs & Mass (\%) & Gain [95\% interval]\\
\midrule
Artist--title pair & 1,108 & 515,742 & 64.222 & 2.948 [2.716, 3.158]\\
Creator ID & 142 & 16,531 & 2.405 & 2.233 [1.241, 3.245]\\
Both & 119 & 9,647 & 1.460 & 2.832 [1.606, 4.235]\\
\bottomrule
\end{tabular}
\end{table}

Holding out an entire chart set need not mean holding out either the song or the author. We therefore compared the test charts with all 12,814 training and validation charts prior to period filtering. We matched songs by artist and title after Unicode NFKC normalisation, case folding and whitespace normalisation, and authors by mapper identifier. This procedure may miss alternative spellings, aliases and collaborators.

Requiring both songs to be absent from training and validation retains nearly two thirds of the test weight (Table~\ref{tab:unseen}). On these comparisons the advantage over Sunny is 2.95 percentage points. The corresponding estimate for new authors is also positive, but rests on only 2.41\% of the weight. Our data therefore tell us considerably more about unfamiliar songs than about unfamiliar authors.

No single chart set accounts for the advantage over Sunny. Omitting each set in turn gives differences between 2.29 and 2.68 points. When we omit about a fifth of the sets at a time, H60 outperforms Sunny in all 500 samples, with a median difference of 2.555 points and a central 95\% range of 2.11 to 2.91 points.

\subsection{Predicting the probability of an ordering}
\begin{table}[t]
\centering
\caption{Probability and ranking accuracy of the ensemble. For the last two rows one observed accuracy is at least 96.5\% and the other is below 96.5\%.}
\label{tab:prob}
\begin{tabular}{llrrr}
\toprule
Split & Selection & Pairs & NLL & Pair accuracy (\%)\\
\midrule
Validation & All & 117,450 & 0.486315 & 77.363\\
Test & All & 788,061 & 0.481317 & 77.292\\
\midrule
Validation & Across 96.5\% & 40,296 & 0.349358 & 85.868\\
Test & Across 96.5\% & 288,509 & 0.316717 & 87.043\\
\bottomrule
\end{tabular}
\end{table}

The ensemble obtains a test NLL of 0.48132, compared with a mean of 0.48445 for the individually calibrated networks (Table~\ref{tab:prob}). The chart-specific scales contribute to these probabilities even though they cannot affect the order of the ratings. Setting all $u_i=0$ while retaining the fitted $d_i$ and repeating the calibration increases validation NLL from 0.48632 to 0.48739, a difference of 0.00108 $[0.00046,0.00170]$.

\begin{figure}[t]
\centering
\begin{tikzpicture}[font=\footnotesize]
\begin{scope}[x=1.11cm,y=.76cm]
\foreach \y/\label in {0/0,1/1,2/2,3/3}{
  \draw[black!15] (0,\y)--(9,\y);
  \node[left] at (0,\y) {\label};
}
\draw[ink] (0,0)--(9,0);
\node[rotate=90] at (-.62,1.5) {Gap (pp)};
\foreach \i/\gap/\mass in {0/.395/7.05,1/.795/7.00,2/-.092/7.93,3/.867/7.89,4/1.466/8.16,5/1.561/9.32,6/2.098/10.38,7/2.764/13.49,8/.025/28.79}{
  \fill[sea] (\i+.19,0) rectangle (\i+.81,\gap);
  \node[font=\scriptsize] at (\i+.5,-.94) {\mass};
}
\foreach \i in {0,...,9}{
  \pgfmathtruncatemacro{\edge}{50+5*\i}
  \node at (\i,-.42) {\edge};
}
\node[anchor=east,font=\scriptsize] at (0,-.94) {Mass (\%)};
\node at (4.5,-1.5) {Predicted probability of the favoured order (\%)};
\end{scope}
\end{tikzpicture}
\caption{Mean predicted probability of the more likely order minus its observed frequency, in percentage points. The figures below the axis give the share of test weight in each bin. Positive differences indicate overconfidence.}
\label{fig:reliability}
\end{figure}
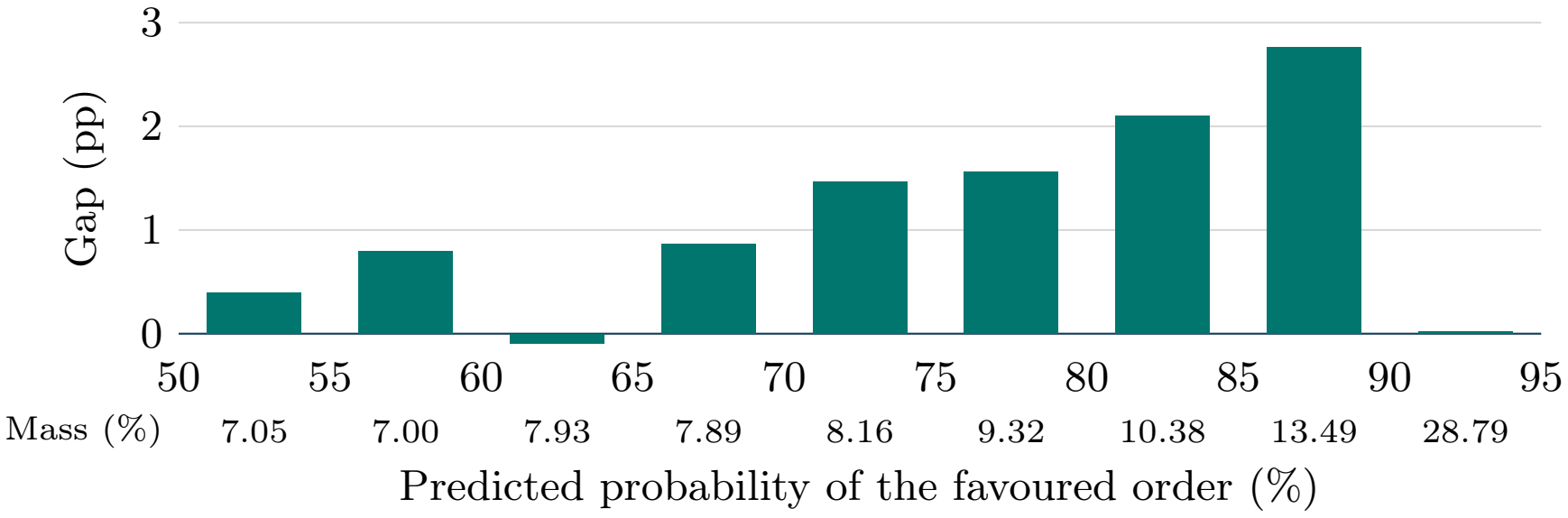

A low average NLL can conceal systematic errors at particular confidence levels. We therefore group test comparisons by the confidence $\max(\widehat P_{ij},1-\widehat P_{ij})$ in the predicted order and count an observed tie as one half. Figure~\ref{fig:reliability} shows that the largest discrepancy occurs between 85\% and 90\%, where a mean prediction of 87.59\% corresponds to an observed frequency of 84.83\%. Agreement is closer in the highest occupied bin (92.95\% predicted and 92.93\% observed), which accounts for 28.79\% of the weight.

Among the 288,509 comparisons in which one accuracy reaches 96.5\% and the other does not, H60 predicts 87.04\% of the orders correctly, compared with 84.72\% for Sunny. Neither figure estimates the probability of attaining 96.5\% on a given chart.

\subsection{Difficulty within a chart}
\label{sec:ablations}
Does emphasising the highest-scoring passages improve the ranking? And do networks trained independently agree on which passages these are? We address both questions on four-key validation data, using three runs per model. The intervals for these exploratory comparisons are not adjusted for multiple testing.

\begin{table}[t]
\centering
\caption{Four-key validation with matched training draws. Gaps are differences in ensemble accuracy (H60 minus alternative, in percentage points) computed before rounding, with 95\% account bootstrap intervals.}
\label{tab:pool}
\begin{tabular}{lrrr}
\toprule
Model & NLL & Accuracy (\%) & Gap [95\% interval]\\
\midrule
H60 & 0.486315 & 77.363 & ---\\
Mean & 0.486982 & 77.127 & $0.235\ [0.031,0.426]$\\
Top 10\% & 0.486809 & 77.071 & $0.291\ [0.109,0.468]$\\
Convolutions only & 0.493730 & 77.034 & $0.328\ [0.121,0.536]$\\
Attention last & 0.486591 & 77.378 & $-0.015\ [-0.141,0.114]$\\
\bottomrule
\end{tabular}
\end{table}

\paragraph{Pooling.}
We replaced Eq.~\eqref{eq:pool} by a weighted average over either all positions or just the highest-scoring 10\% of the note weight and retrained each model from scratch. In the latter case we split the weight at the boundary proportionally among tied positions. Threshold pooling improves ensemble accuracy over these two alternatives by 0.24 and 0.29 points, respectively (Table~\ref{tab:pool}). Both intervals for the difference in NLL include zero, as do the intervals for accuracy if we average the individual networks' results instead of their predictions.

\paragraph{Temporal context.}
Removing the attention and feed-forward sublayers while retaining all twelve convolutional blocks raises validation NLL by 0.00742 $[0.00587,0.00897]$ and lowers pair accuracy by 0.33 points (Table~\ref{tab:pool}). This reduces both capacity and the receptive field (from 60 to 5.17~s), so the comparison cannot isolate the effect of attention. Moving attention after the last block has little effect on either metric. By contrast, removing the six blocks after attention raises NLL from 0.48632 to 0.49026, but also halves the depth of the convolutional stack.

Among the other encoders we examined, one variant used two dilation rates in the last two blocks of each stack (A2-160). The small validation NLL difference from H60 ($-0.00019$ $[-0.00065,0.00023]$) changed sign on the test set (0.48179 vs.\ 0.48132; A2-160 accuracy 77.28\%).

\paragraph{Note density.}
How well could one rank charts knowing only how many notes occur in a short interval? We summed onsets across keys, smoothed the counts with Gaussian kernels of standard deviations 0.125, 0.5 and 2~s and sampled the resulting rates at 50~Hz. For each kernel we pooled $\log(1+\text{notes per second})$ using Eq.~\eqref{eq:pool}. We combined these three features with the log-transformed mean rate and OD by weighted logistic regression on all 4,272,793 training comparisons. This model attained 66.19\% validation accuracy, 11.17 points $[10.55,11.81]$ below H60. These density measures alone thus explain considerably less of the ordering, although the comparison does not distinguish the effects of key identity, holds and temporal context.

\paragraph{Agreement on individual passages.}
We drew 256 validation charts uniformly without replacement and evaluated all three networks in single precision. The median absolute deviation from the stored mixed-precision ratings was 0.0047. Across the three pairs of networks the mean Spearman correlation between rankings of entire charts was 0.996.

To make the corresponding comparison \emph{within} charts, we divided each chart into complete four-second intervals from the first note and averaged $r_t$ over the onsets in each interval. We required at least 16 onsets per interval and eight such intervals per chart, retaining 242 charts from 212 sets. Averaging the three pairwise rank correlations first within each chart and then across charts gave 0.651 (95\% interval $[0.625,0.677]$ from 3,000 bootstrap samples of chart sets). After regressing the ranks on those of interval position, onset count and mean $\log(1+\text{onset rate})$ at the notes (0.5~s kernel), the mean residual correlation was 0.459.

On average, 19.6\% of the note weight lay above $q$, and the highest-scoring tenth received 80.3\% of the derivative in Eq.~\eqref{eq:gradient}. To examine agreement at the upper end of the ranking, we selected each network's top tenth of intervals, rounding down but retaining at least one. Two networks shared 42.3\% of these intervals on average. Independent random selections of the same size would share 8.7\%.

\subsection{Choice of training comparisons}
\label{sec:trainingresults}
\begin{table}[t]
\centering
\caption{Selection of training comparisons. Each network saw approximately 500,000 comparisons with no restriction on the initial rating gaps. Both guided samplers used pilot estimates from the filtered training data. Results are for validation.}
\label{tab:training}
\begin{tabular}{llrr}
\toprule
Training periods & Group draws & NLL & Pair accuracy (\%)\\
\midrule
All eligible & Base & \textbf{0.489783} & 76.916\\
All eligible & Guided & 0.490076 & 76.995\\
Filtered & Base & 0.490892 & 77.258\\
Filtered & Guided & 0.490303 & \textbf{77.319}\\
\bottomrule
\end{tabular}
\end{table}

Contrary to our expectation, filtering periods did not reduce variation between runs. At 500,000 comparisons the standard deviation of validation NLL across three runs increased from 0.00576 to 0.00643 under base sampling and from 0.00469 to 0.00552 under guided sampling. These runs do not isolate the effect of filtering under the full training schedule.

Filtering did, however, improve pair accuracy under both sampling schemes (Table~\ref{tab:training}). Combining it with guided sampling improved accuracy by 0.40 points $[0.23,0.59]$ over the unfiltered base procedure. The latter gave the lowest NLL, although the difference was small ($0.00052$ $[-0.00055,0.00162]$). With the filter in place, guided sampling reduced NLL by 0.00059 $[0.00013,0.00105]$.

At the full budget of 900,000 comparisons, restricting the first 100,000 to reference gaps in $[2,4)$ reduced validation NLL from 0.48991 to 0.48632, a reduction of 0.00359 $[0.00249,0.00459]$. The networks disagreed less often (5.48\% vs.\ 7.05\%), although the change in pair accuracy was inconclusive ($+0.14$ points, $[-0.02,0.28]$). Refilling the groups increased the mean time for this first stage from 10.91 to 36.67 minutes on an RTX A4500 for the same number of comparisons.

\section{Validation with four and seven keys}
\label{sec:keys}
Can the same method rank charts with more lanes and more possible chords? We rebuilt the four- and seven-key samples from the same six releases and trained H60 from scratch for each layout, with three input channels per key (12 or 21 in total).

We used native charts from the 5 November snapshot, checking file hashes and grouping identical note sequences up to a time shift or reflection. Within each layout we reserved about 25\% of accounts and chart sets for testing, then split the development pool as in Sect.~\ref{sec:data}. We report only validation results for this study. No account or chart set occurs in both training and validation for a given layout. However, the layouts share some players, and 868 of the 898 four-key validation sets occur in the earlier study.

In place of the reference networks, we fitted a Bradley--Terry rating for each chart on all training pairs before filtering, with unit slope and a penalty of $0.03\|d\|_2^2/2$ added to the weighted sum of losses. For both the numerator of $S_5$ and the initial $[2,4)$ gap restriction, we required each chart in a pair to have comparisons from at least 20 distinct accounts. We fitted the guided sampler separately on the remaining 431,326 four-key and 135,501 seven-key records. Each layout used three networks and about 900,000 comparisons per network.

As a simpler learned baseline, we fitted a linear Bradley--Terry model on each filtered training pool. Its inputs were duration, note count, mean density, three quantiles of one-second note counts (50th, 90th and 99th), timing tolerance and the fractions of holds, notes in chords and same-key repetitions within 150~ms. We standardised the features on training charts and added $10^{-3}$ times the squared coefficient norm to the weighted mean loss.

\begin{table}[t]
\centering
\caption{Validation pair accuracy (\%) after separate training. Gains (percentage points; 95\% account bootstrap intervals) use the prespecified reference for each layout: Sunny for four keys and official stars for seven.}
\label{tab:keys}
\begin{tabular}{@{}lrrrrrl@{}}
\toprule
Keys & Accounts & Pairs & H60 & Sunny & Stars & Gain [95\% interval]\\
\midrule
Four  & 2,117 & 206,485 & 76.215 & 73.934 & 65.136 & $2.28\ [1.96,2.57]$\\
Seven & 643 & 69,268 & 80.134 & 78.123 & 70.502 & $9.63\ [8.77,10.46]$\\
\bottomrule
\end{tabular}
\end{table}

H60 outperformed both rule-based ratings in each layout (Table~\ref{tab:keys}). On seven keys it exceeded Sunny by 2.01 points $[1.45,2.56]$. The linear model attained 70.30\% with four keys and 73.58\% with seven, behind Sunny in both cases. The layouts differ in their charts and player populations, so the higher accuracy on seven keys cannot be attributed to key count alone.

\section{Discussion and conclusions}
Within-player comparisons let us rate charts for which we have no scores. In four-key osu!mania the ensemble gains 2.55 points over Sunny on the retrospective test and 5.88 over Columnist on common coverage. These gaps compare complete systems. Changing only the pooling rule from averaging to threshold pooling yields a much smaller gain of 0.24 points on validation.

The ranking advantage over Sunny persists on validation when we train separate models for four and seven keys. Both layouts use the same scoring rules in osu!mania. Whether the method works in other VSRGs or a trained model can transfer between layouts remains open.

Matching players cannot equalise practice. A player may practise a favourite chart for weeks but give up on another after two attempts. Even at constant skill this favours a higher maximum on the former. Skill may also change within a period, and abandoned attempts are missing. Our sample favours proficient performances and charts with little variation in scroll velocity. Filtering training periods may further underrepresent players with unusual strengths.

We inspected four-key test results during development and compared two encoders on that sample. The intervals reflect neither model selection nor retraining. Scoring charts before subsequent plays would test the ranking prospectively. Whether ratings improve chart selection also depends on how players use them.

Finally, the networks produce nearly identical whole-chart rankings but share only 42.3\% of the passages they place in the most difficult tenth. To test whether these passages cause players difficulty, we would need to observe where players make mistakes.

\section*{Use of Generative AI}
OpenAI Codex and DeepSeek assisted with literature searches, analysis of experimental records and evaluation code, the design and implementation of diagnostic comparisons, and preparation of the text and figures.

\bibliographystyle{splncs04}
\bibliography{refs}
\end{document}